\documentclass[preprint,12pt]{elsarticle}

\usepackage[T1]{fontenc}
\usepackage[utf8]{inputenc}
\usepackage{amsmath,amssymb}
\usepackage{graphicx}
\usepackage{booktabs}
\usepackage{float}
\usepackage{placeins}

\usepackage{longtable}
\usepackage{array}
\usepackage{url}
\usepackage[hidelinks]{hyperref}

\graphicspath{{./}}
\journal{Artificial Intelligence}
\newcommand{\DC}{\mathrm{DC}}
\newcommand{\cnp}{\mathrm{cnp}}
\newcommand{\clust}{\mathrm{cluster}}
\newcommand{\topm}{\mathrm{topm}}
\newcommand{\retr}{\mathrm{retrieve}}
\newcommand{\concat}{\,\Vert\,}
\newcommand{\R}{\mathbb{R}}

\begin{document}

\begin{frontmatter}

\title{Efficient Concept-Level Representation Learning with Cross-Document Context Awareness}

\author[1]{Kaifeng Hong}

\author[1]{Yinglong Zhang\corref{cor1}} 
\ead{zhang\_yinglong@126.com}

\cortext[cor1]{Corresponding author}

\affiliation[1]{College of Physics and Information Engineering, Minnan Normal University, Zhangzhou, Fujian 363000, China}

\begin{abstract}
Token-level computation and the quadratic cost of self-attention constrain the scope of contextual modeling in conventional language models. Concept-level models substantially reduce encoding costs through semantic compression, yet existing approaches largely focus on intra-document modeling, leaving the potential to redirect these computational savings toward broader information interaction underexplored. Motivated by this gap, we propose XC, a cross-document concept representation learning framework comprising three progressive stages: concept compression, semantic context expansion, and relational enhancement. XC integrates global semantic prototypes and local semantic neighborhoods through cross-attention and adaptive gating, supported by near-linear retrieval strategies. When observed relations are available, relation-enhanced representations further guide semantic context construction. Experiments on five datasets across four types of downstream tasks demonstrate favorable performance, with the core relational module reducing runtime by approximately 70–90\% compared with representative baselines. Further analysis reveals that contextual benefits are task-dependent: observed relations dominate relational tasks, semantic context is often preferable for fine-grained semantic matching, and random neighborhoods can degrade representation quality. These findings suggest that the value of concept compression extends beyond reducing encoding costs to enabling broader information interaction, providing a pathway from intra-document encoding toward corpus-level, relation-aware language representation learning. The source code of this model has been released at https://github.com/hongkaifeng/XC.

\end{abstract}


\end{frontmatter}

\section{Introduction}\label{sec:intro}

Large language models have achieved remarkable progress on numerous tasks \cite{ref21}, yet their computation is still based on tokens as the basic unit: the longer the sequence, the higher the computational cost of self-attention \cite{ref19,ref20}, and the more limited the context that a model can incorporate. Concept-level language models (e.g., LCM \cite{ref3}) compress sentences into concepts that are language- and modality-agnostic, modeling text at a higher level of abstraction and shortening the sequence length by more than an order of magnitude (on the datasets used in this paper, the compression ratio is 27--50$\times$). However, this efficiency gain has not yet been fully exploited: many existing concept models primarily focus on intra-passage prediction and denoising \cite{ref34}, and documents are treated as isolated sequences. In fact, the semantics of a document can often be better understood in the context of its corpus: similar documents provide complementary semantic information, the overall corpus distribution provides a global thematic reference, and observed relations such as citations reveal associations that are difficult to discern from the document alone.

This gives rise to the central question of this paper: can the computation saved by concept compression be redirected toward corpus-level cross-document context interaction? Answering this question poses three challenges. First, cross-document information exists at different scales: global semantic prototypes can summarize the corpus distribution but tend to dilute individual differences, whereas information from locally similar documents is concrete but constrained by neighborhood quality and coverage; how the two can be integrated at a manageable computational cost has not yet been systematically studied. Second, existing context-expansion work has largely proceeded along two separate routes. Retrieval-based methods grounded in semantic similarity implicitly expand context in the embedding space \cite{ref7,ref8}, while graph-structural methods explicitly introduce relations through message passing between nodes \cite{ref10,ref11}; their joint use within compact concept representation frameworks merits further investigation, and it remains unclear how much additional benefit relational information yields relative to pure semantic expansion. Third, graph-structural methods generally assume that structural information is always beneficial, yet the introduction of context may equally introduce redundancy and interference, and its applicability boundary has not been systematically examined in concept-level models.

To address these challenges, this paper poses three progressively formulated research questions:
\begin{itemize}
\item \textbf{RQ1:} How can global semantic background and local fine-grained information be integrated within a compact concept space at a manageable computational cost to achieve cross-document context awareness?
\item \textbf{RQ2:} How do observed relations influence concept representations and the subsequent construction of semantic context, and can they help the model discover effective associations that are difficult to identify through textual similarity alone?
\item \textbf{RQ3:} Under what conditions are different context mechanisms worth introducing, how should their performance gains be weighed against computational cost, and when do semantic and relational information complement each other, become redundant, or interfere?
\end{itemize}

To answer the above questions, this paper proposes the Cross-Document Concept Representation Learning framework (abbreviated as XC), which consists of three successive stages: concept compression, semantic context expansion, and relational enhancement. The first level compresses a document into a concept sequence, freeing computational capacity for subsequent interaction; the second level constructs multi-scale semantic context from global semantic clusters and Top-$m$ retrieval and aggregates it through cross-attention and a dual-layer adaptive gating mechanism; the third level, when observed relations are available, alternates between concept encoding and graph propagation and reorganizes the global clusters and Top-$m$ neighborhoods using the refined representations, forming a progressive chain of ``relations refine representations, representations reorganize context, and context further enhances representations.'' The three levels share a single context aggregation interface, so they can be added or removed level by level, facilitating comparisons of semantic and relational configurations within the same framework.

The main contributions of this paper are as follows:
\begin{itemize}
\item \textbf{Problem level:} We point out that the value of concept compression lies not only in reducing the encoding cost of a single document, but also in freeing computational capacity for corpus-level cross-document interaction. Accordingly, we extend the scope of concept-level modeling from intra-passage prediction and denoising to corpus-level, relation-aware context modeling, and propose a unified modeling framework that progresses from semantic context expansion to relational enhancement.
\item \textbf{Method level:} We propose a multi-scale semantic context mechanism that takes global cluster prototypes and Top-$m$ local neighborhoods as two complementary sources of keys and values, aggregated through unified cross-attention and dual-layer adaptive gating. We also propose two near-linear retrieval strategies, CAP-Top-$m$ and RAP-Top-$m$, among which CAP-Top-$m$ directly reuses the cluster centroids as semantic ranking directions so that global clustering simultaneously serves as the index for local retrieval, thereby reusing a single clustering across both global semantics and local retrieval.
\item \textbf{Relational modeling level:} We propose a relation-enhanced concept encoding scheme, and use the relation-enhanced representations to reorganize the global clusters and Top-$m$ neighborhoods in turn, transforming relational information from a one-time representation refinement module into a structural prior that participates in context construction.
\item \textbf{Empirical level:} We systematically compare the independent and joint benefits of semantic expansion and relation propagation on five text-attributed graph datasets and four types of tasks. Our method achieves the best results on all datasets for concept relevance prediction, with the running time of the core relational module at about 30\% of Odin and 10\% of CDE. We also reveal the conditions under which context mechanisms are effective: observed relations dominate the gains on relational tasks, pure semantic context is often superior on fine-grained semantic matching tasks, and random neighborhoods degrade representations to below the level of the initial document-level concept representations.
\end{itemize}

\section{Related Work}\label{sec:related}

\subsection{Concept-Level Language Models}

The computational granularity of large language models (LLMs) generally remains at the token level, whereas human cognition can process information at a higher level of abstraction. Motivated by this, Meta proposed the Large Concept Model (LCM \cite{ref3}), which defines concepts as high-level semantic units that are language- and modality-agnostic and assumes that one concept corresponds to one sentence. LCM operates in the SONAR sentence embedding space \cite{ref17} (supporting more than 200 languages) and performs autoregressive sentence prediction in the embedding space rather than token-level prediction. Its training objectives include MSE regression and a diffusion-based generative objective, and the model also has a variant operating in the quantized SONAR space. Experiments were conducted at the scale of 1.6B parameters and approximately 1.3T tokens, and were further extended to 7B parameters and 2.7T tokens.

The core contribution of LCM lies in elevating language modeling from the token level to the concept level, with its training tasks being mainly intra-passage prediction and denoising. Building on the fact that concept compression reduces the complexity of base encoding, this paper further investigates how to organize cross-document semantic context at a controllable marginal computational cost; when observed relations are available, it also uses the relation-enhanced concept representations to subsequently construct global clusters and Top-$m$ semantic neighborhoods, thereby advancing context expansion from ``intra-passage prediction and denoising'' to corpus-level, relation-aware representation learning.

\subsection{Context-Enhanced Document Representation}

Context-enhanced document representation aims to encode the information of a document together with that of its neighboring documents into the representation, so as to improve retrieval and downstream task performance. CDE \cite{ref7} points out that document embeddings should not rely solely on the document itself but should also consider neighboring documents. CDE comprises two complementary families of methods: context training that incorporates neighboring documents into the contrastive learning objective, and a two-stage contextual encoding architecture. Unlike CDE, this paper takes compact concept sequences as the basic unit, constructs two complementary semantic contexts from global clusters and Top-$m$ neighborhoods, aggregates them via a cross-attention mechanism, and introduces adaptive gating to dynamically fuse global and local context. This mechanism enables our model to flexibly and finely extend the concept-level contextual receptive field at a relatively low computational overhead.

Recent research has further advanced context enhancement along two dimensions: fine-grained chunks and training-free inference. ConTEB \cite{ref8} points out that long documents in practice are usually split into chunks, and encoding chunks independently loses the context of the document to which they belong (e.g., coreference resolution). To this end, ConTEB constructs a benchmark specifically for evaluating a model's ability to leverage document-level context and proposes the InSeNT training strategy. This strategy uses Late Chunking to share context and introduces an intra-sequence contrastive loss (treating other chunks of the same document as hard negatives), forcing chunks to absorb global document information while preserving their own specificity. Unlike ConTEB, which focuses on chunk-level associations within a single document, this paper constructs a broader semantic neighborhood at the concept level through cross-document global clusters and Top-$m$ retrieval.

In addition, NEAR \cite{ref9} proposes a training-free neighborhood-aware residual framework. Unlike approaches that directly modify the encoder or fine-tune the model, NEAR uses similar records (neighbors) in a memory bank to construct local reference directions and supplements the original embedding through projection residuals, thereby mitigating the interference caused by similar documents. NEAR demonstrates the potential of using ``neighborhood information'' to correct representations, but it mainly relies on static projection residuals and linear fusion; by contrast, this paper operates at the level of dynamic interaction, treating retrieved context as keys/values and performing deep aggregation through cross-attention and an adaptive gating mechanism, thereby achieving more flexible and differentiable feature fusion.

\subsection{Graph-Structure-Based Text Encoding}

Text-attributed graphs (TAGs) deeply fuse the textual semantics of nodes with graph topology, and their representation learning must exploit both textual and structural information. Existing methods can be divided into three categories \cite{ref18}. Pure GNN methods aggregate neighbor information through message passing but are limited by over-smoothing, typically allowing only 2--3 layers, with receptive fields confined to low-order neighbors, and they depend on the quality of initial text features. Pure language model methods (e.g., BERT) can capture deep semantics but treat nodes as isolated sequences and ignore graph topology. LLM-GNN fusion methods attempt to combine the strengths of both; according to the role of the LLM, they can be classified into LLM-as-Enhancer \cite{ref14,ref22,ref31} (using an LLM to enhance text features before feeding them into a GNN), LLM-as-Predictor \cite{ref24,ref32} (converting graph tasks into text generation), and LLM-as-Aligner \cite{ref23} (using a GNN as an adapter jointly optimized with the LLM to achieve cross-modal alignment). Among representative works, GraphFormers \cite{ref28} embed GNNs between Transformer layers; Patton \cite{ref11} designs network-context pretraining tasks to achieve bidirectional enhancement; Odin \cite{ref10} alternately injects multi-hop structure into different semantic depths of the Transformer through TG/TS layers, resolving the layer-count mismatch between shallow GNNs and deep PLMs and proving that its expressive power exceeds that of pure Transformers and pure GNNs; and G2LoRA \cite{ref33} studies the alignment stability of LLM-as-Aligner models on streaming tasks from the perspective of continual learning, pointing out that the differing sensitivities of graph and text encoders to adaptation cause cross-modal drift, and proposing a gradient coordination mechanism.

Our cross-document concept representation learning framework further introduces external semantic enhancement on top of relation-enhanced concept encoding: the document-level concept representations after graph-structural propagation are fed into the semantic context encoding module, producing representations jointly enhanced by neighborhood and global information. Compared with the above works, this paper elevates graph-structural text encoding from the node level to the concept level and emphasizes that relation-enhanced concept representations continue to serve as the basis for organizing global clusters and Top-$m$ semantic neighborhoods, thereby achieving a deep fusion of structural information, semantic information, and subsequent context construction at a more abstract semantic level, rather than treating the graph structure merely as a one-time representation refinement module.

\section{Method}\label{sec:method}

This paper studies the cross-document context expansion of concept-level language models, aiming to leverage both corpus-level semantic commonality and document-specific information at a controllable computational cost. The overall framework consists of three progressive parts: first, a document is compressed into a compact concept sequence, laying the computational foundation for subsequent interaction (Section~\ref{sec:repr}); second, under semantic context encoding, cross-document semantic context is constructed through global semantic clusters, Top-$m$ retrieval, and their adaptive fusion to enhance the document-level concept representation (Section~\ref{sec:xc-s}); finally, when observed relations are available, concept encoding and graph propagation are alternately performed to refine document representations, after which the semantic context is reconstructed and aggregated based on the refined representations (Section~\ref{sec:xc-r}). In this way, relational information both participates in representation learning and determines how subsequent context is organized. Section~\ref{sec:train} introduces the training tasks, and Section~\ref{sec:complexity} analyzes the overall computational complexity.

\textbf{Problem formulation.} We are given a corpus of $N$ documents $\mathcal{D}=\{d_i\}_{i=1}^{N}$, where each document $d_i$ is associated with a text and, optionally, with observed relations that jointly form a text-attributed graph. Our goal is to learn a context-aware document-level representation for each $d_i$ that (i) preserves fine-grained intra-document semantics, (ii) incorporates corpus-level and neighborhood-level context at a controllable computational cost, and (iii) is directly usable for relation prediction, few-shot classification, and retrieval. To this end, we seek to augment the initial sentence-derived concept representation with cross-document context and structural priors while keeping the marginal cost of context interaction near-linear in the corpus size.

\subsection{Concept-Level Representation}\label{sec:repr}

To achieve efficient context modeling on large-scale corpora, this section constructs a concept-level representation space. Since the length of a concept sequence is far smaller than that of a token sequence, i.e., $L_{\mathrm{conp}} \ll L_{\mathrm{token}}$, sentence-level semantic compression converts tokens into concepts and reduces the complexity of the standard self-attention mechanism from $\mathcal{O}(L_{\mathrm{token}}^2 \cdot d)$ to $\mathcal{O}(L_{\mathrm{conp}}^2 \cdot d)$, where $d$ denotes the dimensionality. This reduction in sequence length alleviates the computational bottleneck of encoding long texts and reserves computational capacity for subsequently introducing global, local, and structural context interactions in the corpus-level space.

Following the concept model \cite{ref3}, each sentence corresponds to one concept. To convert a document into a concept sequence, given a set of $N$ documents $\mathcal{D} = \{d_i\}_{i=1}^{N}$, where $d_i$ denotes the $i$-th document, we first use a sentence splitter $\mathrm{seg}$ to partition document $d_i$ into a sentence sequence $\mathrm{seg}(d_i) = S_i = \{s_{i,t}\}_{t=1}^{L_i}$, where $L_i$ is the number of sentences in document $d_i$. We then use a sentence encoder $f_{\mathrm{enc}}(\cdot)$ to form the concept sequence of the document $\cnp_i = \{c_{i,t}\}_{t=1}^{L_i}$, with $c_{i,t} = f_{\mathrm{enc}}(s_{i,t}) \in \R^d$. Finally, we prepend $c_i^{\DC}$ to $\cnp_i$ to form $c_i$, which stores the document-level concept representation:
\begin{equation}
c_i = c_i^{\DC} \concat \cnp_i
\label{eq:1}
\end{equation}
where $\Vert$ denotes sequence-wise concatenation (i.e., concatenation along the sequence dimension), and the initial value of the document-level concept representation is $c_i^{\DC} = \mathrm{Mean}(\cnp_i)$, with $\mathrm{Mean}(\cdot)$ denoting average pooling over the sequence.

\subsection{Semantic Context Encoding (XC-S)}\label{sec:xc-s}

Targeting RQ1, this section takes the document-level concept representation as the basis and studies three cross-document semantic modeling schemes: global cluster matrices, Top-$m$ semantic retrieval, and global--local fusion modeling. Global semantic clusters aggregate the document-level concept representations of semantically similar documents to construct prototype vectors reflecting the overall semantic distribution of the corpus; Top-$m$ retrieval selects the $m$ documents most semantically similar to a target document to construct document-specific local semantic context. The first two schemes respectively aggregate the corresponding cross-document concept semantic information through cross-attention, and the fusion scheme further integrates the two via adaptive gating, thereby integrating cross-document concept semantic information at a low computational cost and enhancing the context-awareness of the document-level concept representation.

Specifically, both the global semantic clusters and Top-$m$ retrieval enhance the document-level concept representation through cross-attention over a context matrix $H$, and the fusion scheme further introduces an adaptive gating mechanism. For document $d_i$, taking the current document-level concept representation $c_i^{\DC}$ as the Query and $H$ as the Key and Value, information is aggregated through standard multi-head cross-attention:
\begin{equation}
c_i^{T} = \mathrm{LayerNorm}\big( c_i^{\DC} + \mathrm{CrossAttn}(c_i^{\DC}, H, H) \big)
\label{eq:2}
\end{equation}
where $T$ is either ``cluster'' or ``topm'', denoting the two different contexts; $\mathrm{CrossAttn}(\cdot)$ implicitly contains learnable linear projections $W_Q, W_K, W_V$, scaled dot-product attention, and Softmax normalization; and $\mathrm{LayerNorm}(\cdot)$ denotes layer normalization.

Under the above unified framework, the core difference among different methods lies in how the context matrix $H$ is constructed. To this end, this paper designs two complementary sources of context: global semantic clusters provide corpus-level semantic reference through semantic prototypes, while Top-$m$ retrieval provides document-specific local semantic information through the concept representations of similar documents.

\subsubsection{Global Semantic Cluster (CLU)}\label{sec:clu}

To mitigate the adverse effect of high-dimensional sparsity on clustering quality, we first apply dimensionality reduction (UMAP \cite{ref35}) to map the document-level concept representations into a low-dimensional manifold space, and then obtain $K$ semantically cohesive concept clusters through clustering. Finally, we average all document-level concept representations $c_i^{\DC}$ within each cluster to obtain the semantic center of that cluster, i.e., the global concept cluster centroid:
\begin{equation}
\mathrm{cluster}_k = \frac{1}{|C_k|}\sum_{i\in C_k} c_i^{\DC}
\label{eq:3}
\end{equation}
where $k = 1, 2, \dots, K$, $C_k$ denotes the set of document indices contained in the $k$-th cluster, $|C_k|$ is the number of samples in that cluster, and $\mathrm{cluster}_k$ represents the centroid of the $k$-th cluster.

We concatenate all $K$ cluster centroids row-wise to form the global cluster context matrix $H_L^{\clust} \in \R^{K\times d}$:
\begin{equation}
H_L^{\clust} = [\mathrm{cluster}_1; \mathrm{cluster}_2; \mathrm{cluster}_3; \dots; \mathrm{cluster}_K] \in \R^{K\times d}
\label{eq:4}
\end{equation}
Then we substitute $H_L^{\clust}$ into the unified framework of Eq.~\eqref{eq:2} to obtain the global-cluster-enhanced document-level concept representation $c_i^{\clust}$.

\subsubsection{Top-\texorpdfstring{$m$}{m} Neighborhood Context Matrix}\label{sec:topm}

Global semantic clusters cannot fully reflect the specific semantic information of a single document. To this end, we construct a local context matrix composed of similar document-level concept representations for each document. Given the set of document-level concept representations $\{c_i^{\DC}\}_{i=1}^{N}$ of $N$ documents, where $c_i^{\DC}$ is the document-level concept representation of the $i$-th document, the goal of Top-$m$ retrieval is to find, for each document $i$, the $m$ documents with the highest cosine similarity to it:
\begin{equation}
R_i^{\retr} = \mathrm{Top}\text{-}m\left( \frac{(c_i^{\DC})^{\top} c_j^{\DC}}{\|c_i^{\DC}\|\,\|c_j^{\DC}\|} \right)_{j=1,\, j\neq i}^{N}
\label{eq:5}
\end{equation}
Top-$m$ returns the indices of the $m$ documents with the highest scores. According to different requirements for precision and efficiency, we design three retrieval strategies.

\textbf{Exact Retrieval:} directly compute the cosine similarity between all document pairs and select the Top-$m$ as the semantic neighborhood. The time complexity of this method is $\mathcal{O}(N^2 d)$ and the space complexity is $\mathcal{O}(N^2)$, which limits its applicability to real-world large-scale scenarios.

\textbf{Random-Axis Projection Retrieval (RAP-Top-$m$):} Inspired by TANGNN \cite{ref5}, to avoid constructing an $N\times N$ similarity matrix, we perform one-dimensional sorting of documents along multiple controlled non-orthogonal ranking directions, take the window around the target document in each direction as candidates, and then compute the exact cosine similarity within the candidate pool. This method sorts documents along multiple reference directions, first screening candidates and then computing the exact similarity of the candidate documents. We first compute the average semantic direction $h$ of all documents:
\begin{equation}
\mu = \frac{1}{N}\sum_{i=1}^{N} c_i^{\DC}, \quad h = \frac{\mu}{\|\mu\|_2}
\label{eq:6}
\end{equation}
Then we generate $P$ random directions $a$, each forced to be orthogonal to $h$, and ensure that the correlation between directions does not exceed a threshold $\tau$:
\begin{equation}
r_p \sim \mathcal{N}(0, I), \quad a_p' = r_p - (r_p^{\top} h)\, h, \quad a_p = \frac{a_p'}{\|a_p'\|_2}
\label{eq:7}
\end{equation}
where the constraint $|a_i^{\top} a_j| < \tau$ is required, and we finally obtain the random direction matrix:
\begin{equation*}
A = [a_1^{\top}; a_2^{\top}; \dots; a_P^{\top}] \in \R^{P\times d}, \quad A h = \mathbf{0}_P
\end{equation*}
For the $p$-th random direction, we compute the projection scores of all documents and sort them:
\begin{equation}
s_i^p = a_p^{\top} c_i^{\DC}, \quad \pi_p = \mathrm{argsort}(s^p, \text{descending})
\label{eq:8}
\end{equation}
For document $i$, we locate its position $\mathrm{pos}_p^i$ in the $p$-th sorted space and take the documents within a symmetric window of size $w$ centred at this position, excluding the document itself, as candidates $\mathrm{Win}_i^p$:
\begin{equation}
\begin{aligned}
\mathrm{Win}_i^p = \big\{\, \pi_p[j] \;\big|\;& \max(0,\, \mathrm{pos}_p^i - \lfloor w/2 \rfloor) \le j \le \min(N-1,\, \mathrm{pos}_p^i + \lfloor w/2 \rfloor),\\
& j \neq \mathrm{pos}_p^i \,\big\}
\end{aligned}
\label{eq:9}
\end{equation}
Then we take the union of the candidate sets from all $P$ random directions to obtain the union $\mathrm{Pool}_i$:
\begin{equation}
\mathrm{Pool}_i = \bigcup_{p=1}^{P} \mathrm{Win}_i^p, \quad |\mathrm{Pool}_i| \le \min(N-1,\, P w)
\label{eq:10}
\end{equation}
For each node in the candidate pool, we compute the cosine similarity $\mathrm{score}(\cdot)$ in the original high-dimensional space and select the Top-$m$ as the final semantic neighborhood $R_i^{\retr}$:
\begin{equation}
\mathrm{score}_{ij} = \frac{(c_i^{\DC})^{\top} c_j^{\DC}}{\|c_i^{\DC}\|\,\|c_j^{\DC}\|}, \;\; j\in \mathrm{Pool}_i, \quad R_i^{\retr} = \mathrm{Top}\text{-}m(\mathrm{score}_{i\cdot})
\label{eq:11}
\end{equation}
If the candidate pool of a document contains fewer than $m$ documents, the available candidates are repeated to fill the $m$ slots; if the pool is empty, the procedure falls back to an exact Top-$m$ computation over all documents. Let $q$ denote the number of ranking directions ($q=P$ for RAP-Top-$m$ and $q=K$ for CAP-Top-$m$) and $M=\frac{1}{N}\sum_{i=1}^{N}|\mathrm{Pool}_i|$ the average candidate pool size, with $M\le\min(N-1,qw)$. Computing the projections costs $\mathcal{O}(Nqd)$, sorting the documents along each direction costs $\mathcal{O}(qN\log N)$, collecting the windows costs $\mathcal{O}(qNw)$, and the exact re-ranking costs $\mathcal{O}(NMd)$; if the candidates are fully sorted before selection, the re-ranking term becomes $\mathcal{O}(NM\log N)$, and with a heap of size $m$ it is $\mathcal{O}(NM\log(m+1))$. The overall retrieval cost is
\begin{equation*}
\mathcal{O}\big( N q d + q N \log N + q N w + N M (d + \log N) \big).
\end{equation*}
These bounds exclude the one-off cost of upstream clustering and of generating the ranking directions. With fixed ranking-direction counts, embedding dimensionality, and candidate-window size, the retrieval cost is quasi-linear in the corpus size, i.e., $\mathcal{O}(N\log N)$.

\textbf{Cluster-Axis Projection Retrieval (CAP-Top-$m$):} RAP-Top-$m$ adopts random directions and lacks semantic interpretability. To this end, we propose CAP-Top-$m$, which directly reuses the cluster centroid matrix $H_L^{\clust} \in \R^{K\times d}$ obtained from unsupervised clustering in Section~\ref{sec:clu} as deterministic semantic directions, achieving near-linear retrieval while preserving interpretability.

Specifically, we $\ell_2$-normalize the document concept representation matrix $E = [c_i^{\DC}]_{i=1}^{N}$ and the cluster centroid matrix $H_L^{\clust}$ respectively, and compute the direction-space representation:
\begin{equation}
S = E \cdot H_L^{\top} \in \R^{N\times K}
\label{eq:12}
\end{equation}
where $K$ is the number of cluster centroids, and $S_{ik}$ denotes the similarity between document $i$ and the $k$-th semantic cluster centroid.

For each cluster centroid direction $k \in \{1, \dots, K\}$, we extract the projection column $S_{:,k}$ and sort it in descending order of scores to obtain the sorted index sequence $\pi_k$:
\begin{equation}
\pi_k = \mathrm{argsort}(S_{:,k}, \text{descending})
\label{eq:13}
\end{equation}
We record the position $\mathrm{pos}_k^i$ of each node $i$ in the sorted space. Semantically similar documents have close projection scores along the same cluster centroid direction and therefore cluster together in the sorted space.

After obtaining the sorted sequences $\pi_k$ and positions $\mathrm{pos}_k^i$ for the $K$ directions, we follow the window truncation, candidate pool fusion, and exact re-ranking procedure of RAP-Top-$m$ described earlier (see Eqs.~\eqref{eq:9}--\eqref{eq:11}) to obtain the final semantic neighborhood $R_i^{\retr}$. The difference is that CAP-Top-$m$ uses data-driven semantic cluster centroids instead of random directions.

We concatenate the document-level concept representations of all documents in the neighborhood $R_i^{\retr}$ row-wise to form the Top-$m$ context matrix $H_i^{\topm} = [c_j^{\DC}]_{j\in R_i^{\retr}} \in \R^{m\times d}$. Then we substitute $H_i^{\topm}$ into the unified framework of Eq.~\eqref{eq:2} to obtain the Top-$m$-enhanced document-level concept representation $c_i^{\topm}$.

A comparison of the three Top-$m$ retrieval methods is shown in Table~\ref{tab:1}.

\begin{table}[H]
\centering
\caption{Comparison of the three Top-$m$ methods.}
\label{tab:1}
\small
\resizebox{\textwidth}{!}{%
\begin{tabular}{@{}llccl@{}}
\toprule
Method & Source of ranking directions & Constructs $N\times N$? & Complexity & Applicable scenario\\
\midrule
Exact & --- & Yes & $\mathcal{O}(N^2 d)$ & Small-scale datasets\\
RAP-Top-$m$ & Random controlled non-orthogonal & No & $\mathcal{O}(N P d + P N \log N + P N w + N M (d+\log N))$ & Large-scale datasets\\
CAP-Top-$m$ & Cluster centroids & No & $\mathcal{O}(N K d + K N \log N + K N w + N M (d+\log N))$ (when clusters are already generated) & Large-scale datasets\\
\bottomrule
\end{tabular}}
\end{table}

where $N$ is the number of documents, $P$ is the number of random directions in RAP, $K$ is the number of cluster centroids, $M$ is the average candidate pool size, and $|\mathrm{Pool}_i|$ is the candidate pool size of document $i$.

\subsubsection{Dual Gating Fusion (DGF)}\label{sec:dgf}

Global semantic clusters and Top-$m$ retrieval respectively provide corpus-level (macro) semantic reference and document-specific local semantic information, which are complementary. Considering that different documents depend on the two types of context to different degrees, this paper introduces a dual-layer adaptive gating mechanism to dynamically fuse the global, local, and document-intrinsic semantic information.

After obtaining the global-cluster-enhanced document-level concept representation $c_i^{\clust}$ and the Top-$m$-enhanced document-level concept representation $c_i^{\topm}$, we introduce dual-layer gating fusion. The gating weight $\gamma_c$ controls the proportion of the two types of context:
\begin{equation}
c_i = \gamma_c \odot c_i^{\clust} + (1 - \gamma_c)\odot c_i^{\topm}
\label{eq:14}
\end{equation}
$\gamma_c$ and $\gamma_t$ control the mixing strength between the original document-level concept representation and the context-enhanced document-level concept representation:
\begin{equation}
c_i^{\mathrm{gate}} = \gamma_t \odot c_i + (1 - \gamma_t)\odot c_i^{\DC}
\label{eq:15}
\end{equation}
where $\odot$ denotes element-wise multiplication, $c_i$ is the result of external feature fusion, and $c_i^{\mathrm{gate}}$ is the gating-enhanced document-level concept representation. Both gates are produced by a two-output gating network applied to the concatenation $[\,c_i^{\DC}; c_i^{\clust}; c_i^{\topm}\,]\in\R^{3d}$: $\gamma_c$ is the weight of the global cluster context within the external context, and $\gamma_t$ is the weight of the original document-level concept representation against the external context. Each gate is a document-specific scalar in $(0,1)$ that is broadcast over the feature dimension, and the fused representation is followed by layer normalization.

The inner gating is used to balance global and local semantic information, and the outer gating is used to control the influence of cross-document context on the original document-level concept representation, thereby achieving adaptive enhancement of the semantics of the document-level concept representation.

\subsection{Relational Concept Encoding (XC-R)}\label{sec:xc-r}

Documents may have known relations such as citations and links. This section leverages these relations to supplement textual semantics: it first encodes the concept sequence within a document, then aggregates information from related documents, and finally constructs the global clusters and Top-$m$ neighborhoods of Section~\ref{sec:xc-s} based on the updated representations. Existing studies (GraphFormers \cite{ref28}, Patton \cite{ref11}, Odin \cite{ref10}) promote the deep fusion of textual and structural information through joint encoding, and this paper follows this strategy.

\subsubsection{Document Relations and Input Representation}

We treat each document as a node and the known relations between documents as edges, obtaining a graph $G = (V, E)$, where $V$ denotes the set of document nodes and $E$ the set of relation edges. Documents directly connected to document $i$ are called its neighbors, with the index set denoted by $\mathcal{N}_i$. Each document takes the concept sequence constructed by Eq.~\eqref{eq:1} in Section~\ref{sec:repr} and prepends an empty graph placeholder to form the initial input sequence $c_i^{0} = c_i^{\mathrm{graph},0} \concat c_i^{\DC} \concat \cnp_i$, where $c_i^{\mathrm{graph},0} = \mathbf{0}_d \in \R^{d}$ is the initially empty graph placeholder reserved for incorporating relational information during subsequent graph propagation.

\subsubsection{Alternating Update of Document Semantics and Relational Information}

The model alternately updates the document-level concept representation through concept sequence encoding and graph-structural information propagation. In each iteration, it first performs concept sequence encoding by combining the concept sequence with the document-level concept representation to update the concept representation; subsequently, it propagates the information of neighboring documents through the graph structure to further enhance the document-level concept representation. The updated document-level concept representation participates in the next round of concept sequence encoding, thereby realizing the iterative interaction between intra-document semantics and cross-document relational information.

We first use $c_i^0$ and obtain the initial concept representation $c_i^1$ of the model at the first layer through intra-document encoding, with the specific procedure identical to Eqs.~\eqref{eq:19}--\eqref{eq:21}. In subsequent iterations, graph-structure aggregation \cite{ref29} of neighboring document-level concept information (Eqs.~\eqref{eq:16}--\eqref{eq:18}) and intra-document concept encoding (Eqs.~\eqref{eq:19}--\eqref{eq:21}) alternate:
\begin{equation}
c_{\mathcal{N}_i}^{(l)} = \mathrm{AGG}_{G}\big( \{(c_j^{\DC})^{(l)}\}_{j\in \mathcal{N}_i} \big)
\label{eq:16}
\end{equation}
\begin{equation}
c_i^{\mathrm{graph},l} = \sigma\big( W_g [\, (c_i^{\DC})^{(l)} \concat c_{\mathcal{N}_i}^{(l)} \,] \big)
\label{eq:17}
\end{equation}
\begin{equation}
\tilde{c}_i^{l} = c_i^{\mathrm{graph},l} \concat c_i^{l}[1:]
\label{eq:18}
\end{equation}
\begin{equation}
c_i^{(l+1)'} = \mathrm{LN}\big( \tilde{c}_i^{l} + \mathrm{MHA}_{\mathrm{asy}}(\tilde{c}_i^{l}) \big)
\label{eq:19}
\end{equation}
\begin{equation}
c_i^{(l+1)} = \mathrm{LN}\big( c_i^{(l+1)'} + \mathrm{MLP}(c_i^{(l+1)'}) \big)
\label{eq:20}
\end{equation}
\begin{equation}
(c_i^{\DC})^{(l+1)} = \mathrm{Mean}\big( c_i^{(l+1)} \big)
\label{eq:21}
\end{equation}
In these equations, $\mathrm{AGG}_G$ is a graph aggregation function (e.g., the GraphSAGE aggregation operator \cite{ref29}); $\mathcal{N}_i$ is the neighbor set of node $i$, and $c_{\mathcal{N}_i}^{(l)}$ is the aggregated representation of its neighbors; Eq.~\eqref{eq:18} writes the aggregated graph representation into the first position of the sequence, i.e., it replaces the graph placeholder rather than the document-level concept token $c_i^{\DC}$; $\Vert$ denotes sequence-wise concatenation; $W_g$ is a learnable projection matrix; $\sigma$ is the Sigmoid activation function; $\mathrm{MHA}_{\mathrm{asy}}$ is asymmetric multi-head attention; $\mathrm{LN}$ is layer normalization; $\mathrm{MLP}$ is a multi-layer perceptron; $\mathrm{Mean}$ is the mean operation; $c_i^l$ is the concept sequence of node $i$ at layer $l$, and $(c_i^{\DC})^{(l)}$ is its corresponding document-level concept representation.

In each subsequent iteration $l$, for each node $i$, the model first aggregates the document-level concept representations of the node's neighborhood (Eqs.~\eqref{eq:16}--\eqref{eq:17}) to obtain the graph-structure representation $c_i^{\mathrm{graph},l}$ and replaces the graph placeholder with the aggregated graph representation (Eq.~\eqref{eq:18}); it then updates the concept encoding through the concept sequence encoding step (Eqs.~\eqref{eq:19}--\eqref{eq:20}), and finally updates its document-level concept via average pooling (Eq.~\eqref{eq:21}) as the input to the next layer.

\subsubsection{Context Expansion Based on Updated Representations}

After $L$ rounds of updates, the final concept sequence is pooled to obtain the document representation $(c_i^{\DC})^{(L)}$ that fuses textual and relational information. Subsequently, the updated representations of all documents are fed into the method of Section~\ref{sec:xc-s} to reconstruct the global clusters and Top-$m$ neighborhoods and complete context fusion. In this way, document relations both participate in representation updates and influence the subsequent retrieval and grouping of similar documents.

\subsection{Training Tasks}\label{sec:train}

This paper adopts concept relevance prediction and masked concept prediction to learn inter-document associations and intra-document semantics, and constrains representation drift through geometric regularization.

\textbf{(1) Concept Relevance Prediction.} This task brings the representations of related documents closer and distinguishes them from the representations of negative-sample documents. Specifically, we predict whether two documents are related by comparing the document-level concept representations $c_i^{\DC}$ produced by the model for masked nodes. This task is implemented through in-batch negative sampling: for each document $i$, its positive sample set is $P_i$ and its negative sample set consists of the other documents in the batch, $N_i^{\mathrm{neg}}$:
\begin{equation}
\mathcal{L}_1 = -\sum_{i\in M_v}\sum_{j\in P_i} \log \frac{\exp\big((c_i^{\DC})^{\top} c_j^{\DC}\big)}{\exp\big((c_i^{\DC})^{\top} c_j^{\DC}\big) + \sum_{u\in N_i^{\mathrm{neg}}}\exp\big((c_i^{\DC})^{\top} c_u^{\DC}\big)}
\label{eq:22}
\end{equation}
where $M_v$ is the set of sampled documents and $u$ is a negative sample within the batch. This loss encourages the document-level concept representation to be close to the representations of its positive samples while staying away from negative samples, thereby achieving discriminative modeling among documents at the semantic or structural level. For the semantic supervision configuration, the positive sample set is constructed by sampling from documents in the same cluster or the Top-$m$ neighborhood, and the corresponding loss is denoted as $\mathcal{L}_1'$. For the relational supervision configuration, the positive sample set is constructed by sampling from the neighbor set, and the corresponding loss is denoted as $\mathcal{L}_1$ (shared by the relational supervision and relational-supervision-plus-reconstruction configurations); see Table~\ref{tab:2}. XC-S does not perform explicit graph message passing, but may receive relational supervision through graph-based positive pairs.

\textbf{(2) Masked Concept Prediction.} Some concepts within the concept sequence are randomly masked, and the model is required to recover their original vectors based on the context:
\begin{equation}
\mathcal{L}_2 = \frac{1}{|M_c|}\sum_{(i,j)\in M_c} \big\| c_{i,j}^{(L)} - Y_{ij} \big\|_2^2
\label{eq:23}
\end{equation}
where $c_{i,j}^{(L)}$ is the concept encoded by the model at the masked position $j$ within document $i$ after the $L$-th iteration, $M_c$ is the set of (document, position) pairs of all masked concepts in the current batch, $Y_{ij}$ is the original content of the masked concept (i.e., $c_{i,j}$, see Section~\ref{sec:repr}), and $|M_c|$ is the total number of masked concepts in the current batch. This loss uses the mean squared error (MSE) as the reconstruction loss and directly optimizes the Euclidean distance between the concepts output by the model and the original concepts, prompting the model to learn concept representations that preserve fine-grained semantic information.

\textbf{(3) Geometric Regularization.} To constrain the output representations from deviating from the initial concept space, a constraint is imposed on the unmasked positions:
\begin{equation}
\mathcal{L}_3 = \frac{1}{|B|}\sum_{(i,j)\in B} \big\| c_{i,j}^{(L)} - c_{i,j}^{(0)} \big\|_2
\label{eq:24}
\end{equation}
where $c_{i,j}^{(0)}$ is the original concept representation of the input (see Section~\ref{sec:repr}), $B$ is the set of (document, position) pairs of unmasked concepts in the current batch, and $|B|$ is the size of this set. This loss constrains the hidden states output by the model to maintain a small Euclidean distance from the initial input embeddings. This task, together with masked concept prediction, is used with weighting only in the third configuration (relational supervision + reconstruction), as shown in Table~\ref{tab:2}, where $a$ and $b$ are fixed weights whose values are tuned in the experimental section.

\begin{table}[H]
\centering
\caption{Comparison of the three training configurations.}
\label{tab:2}
\small
\resizebox{\textwidth}{!}{%
\begin{tabular}{@{}llll@{}}
\toprule
Configuration & Name & Source of training positives $P_i$ & Loss\\
\midrule
Semantic supervision & Pure semantic baseline & Documents in the same cluster $\cup$ Top-$m$ semantic neighborhood & $\mathcal{L}_1'$\\
Relational supervision & Semantic context encoding & Original graph-structure neighbors & $\mathcal{L}_1$\\
Relational supervision + reconstruction & Relation-enhanced concept encoding & Original graph-structure neighbors & $\mathcal{L}_1 + a\mathcal{L}_2 + b\mathcal{L}_3$\\
\bottomrule
\end{tabular}}
\end{table}

\subsection{Computational Complexity and Efficiency Analysis}\label{sec:complexity}

To verify whether the proposed framework still meets the computational requirements of large-scale corpora after introducing multi-source context expansion, this section conducts an asymptotic complexity analysis. For language modeling on large-scale corpora, the core computational bottleneck lies in the quadratic complexity of the Transformer self-attention mechanism \cite{ref19}. Prior work \cite{ref3} (e.g., LCM) has pointed out that compressing token sequences into concept sequences can effectively reduce the computational cost of base encoding. Specifically, given an original token sequence of length $L_{\mathrm{token}}$, the computational complexity of the standard self-attention mechanism is $\mathcal{O}(L_{\mathrm{token}}^2 \cdot d)$ (where $d$ is the hidden dimension). Through sentence-level semantic compression, the input sequence length is reduced to $L_{\mathrm{conp}}$, so that the base encoding complexity is reduced to $\mathcal{O}(L_{\mathrm{conp}}^2 \cdot d)$. Defining the concept compression ratio $\rho = L_{\mathrm{token}} / L_{\mathrm{conp}}$, the pairwise attention cost is reduced by a factor of $\rho^2$ at the same hidden dimension. The quadratic reduction applies to pairwise attention computation rather than to the entire Transformer layer or to the end-to-end pipeline.

On this basis, this section focuses on a more critical question: after concept compression frees up computational capacity, what is the marginal cost of introducing global, local, and structural context?

For semantic context encoding, the clustering and retrieval procedures do not introduce additional trainable neural parameters, whereas context aggregation uses trainable cross-attention projections. The computational complexity of global cluster cross-attention is $\mathcal{O}(N \cdot K \cdot d)$, where $K$ is the number of clusters and $N$ is the number of documents. Since $K \ll N$, this effectively avoids the prohibitively large computational overhead of $\mathcal{O}(N^2)$ on large-scale datasets. In addition, the proposed CAP-Top-$m$ (Eqs.~\eqref{eq:12}--\eqref{eq:13}) reuses cluster centroids as deterministic ranking directions for window truncation, with a retrieval complexity of $\mathcal{O}(NKd + KN\log N + KNw + NM(d+\log N))$, following the notation of Section~\ref{sec:topm}. When $K$ and $w$ are fixed, the local retrieval cost is quasi-linear in the number of nodes $N$.

In relational concept encoding (Section~\ref{sec:xc-r}), the alternating module consists of $L_e=4$ Transformer layers and $L_g=3$ GNN aggregation layers, so that $L_g=L_e-1$ and the number of alternating iterations is $L=L_g$. To control computation and memory overhead, this paper follows the layer-wise forward sampling strategy of GraphSAGE \cite{ref29}. In each aggregation layer, the model samples only a fixed number $S$ (set to 5 in this paper) of 1-hop neighbors to participate in feature aggregation. After $L_g$ layers of recursive aggregation, the computational complexity of the graph aggregation step alone is approximately:
\begin{equation*}
\mathcal{O}_{\mathrm{agg}} = \mathcal{O}(N \cdot S^{L_g} \cdot d)
\end{equation*}
Since $L_g$ is a small fixed constant (3 in this paper), $S^{L_g}$ is a finite, fixed threshold. This strategy avoids the memory pressure of directly constructing the full-graph adjacency matrix ($\mathcal{O}(N^2)$) or dense aggregation, keeping the overhead of graph aggregation within a relatively controllable range.

The end-to-end cost also includes sentence embedding extraction, clustering, feature projections, feed-forward networks, and local context aggregation; the analysis above therefore characterizes the scaling of each module rather than a single closed-form expression for the whole pipeline. Under the computational savings provided by prior work such as LCM ($L_{\mathrm{conp}} \ll L_{\mathrm{token}}$), global interaction, local retrieval, and graph aggregation all stay at quasi-linear or constant levels once $K \ll N$ and $S^{L_g} \ll N$.

\section{Experiments}\label{sec:exp}

All experimental results are reported in tabular form, so that the compared configurations can be read off directly. Unless otherwise stated, in all result tables the best value in each metric column is highlighted in bold and the second-best value is underlined; for metrics where higher is better (PRC, accuracy, and Recall@$k$), the largest value is regarded as best, whereas for running time the smallest value is regarded as best. Notably, all experiments are conducted on a single consumer-grade GPU (NVIDIA GeForce RTX 4060 with 8 GB of GPU memory), demonstrating the practical feasibility of the proposed framework under limited computational resources.

\subsection{Datasets}\label{sec:datasets}

This paper uses five text-attributed graph datasets: Cora \cite{ref12}, Citeseer \cite{ref13,ref38}, PubMed \cite{ref12,ref37}, Arxiv2023 \cite{ref14}, and OGBN-Products \cite{ref15}. Since the OGBN-Products dataset is relatively large, we use the subset partitioned for it in \cite{ref16}. The statistics are shown in Table~\ref{tab:3}. Label retrieval examines the representation's ability to distinguish fine-grained labels, while classification examines discriminative ability under few-shot conditions; the two have different requirements on class granularity. For the Arxiv2023 and OGBN-Products subsets, we merge similar fine-grained classes into coarse classes, using the fine-grained classes for label retrieval and the coarse classes for document classification; the class mappings are given in \ref{app:B}.

\begin{table}[H]
\centering
\caption{Statistics of the datasets.}
\label{tab:3}
\small
\resizebox{\textwidth}{!}{%
\begin{tabular}{@{}lccccccc@{}}
\toprule
Dataset & \#Documents & Avg. tokens & Avg. concepts & Compression ratio $\rho = L_{\mathrm{token}}/L_{\mathrm{conp}}$ & \#Edges & \#Fine classes & \#Coarse classes (merged)\\
\midrule
Cora & 2,708 & 187.42 & 6.41 & 29.24 & 5,429 & 7 & 7\\
Citeseer & 3,186 & 196.28 & 7.20 & 27.25 & 4,277 & 6 & 6\\
PubMed & 19,717 & 391.00 & 7.84 & 49.86 & 44,338 & 3 & 3\\
Arxiv2023 & 46,198 & 257.40 & 7.36 & 34.98 & 78,543 & 40 & 9\\
OGBN-Products (subset) & 54,025 & 163.18 & 5.02 & 32.50 & 74,420 & 47 & 11\\
\bottomrule
\end{tabular}}
\end{table}

\subsection{Experimental Setup}\label{sec:setup}

The pretraining batch size is 32, training runs for 10 epochs, and the training/validation/test split ratio is 80\%/10\%/10\%. Hyperparameters and model checkpoints are selected using validation performance before the final test evaluation. We first use the Punkt \cite{ref30} sentence splitter in NLTK for sentence segmentation, then use a frozen SentenceBERT \cite{ref6} to encode sentences into concept vectors, and adopt mean pooling to generate document-level representations.

The relation-enhanced concept model consists of four Transformer layers and three GNN layers in alternation, with each GNN layer sampling 5 neighbors. The learning rates of the concept encoder and the neighbor aggregation module are $5\times10^{-5}$ and $1\times10^{-3}$, respectively, and the concept mask ratio is 15\%; the learning rate of the semantic context encoding model is $1\times10^{-3}$.

Clustering and Top-$m$ retrieval use the document representations of all nodes, which is a transductive setting, and do not use class labels. Concept relevance prediction separately partitions training edges, validation edges, and test edges. For relation prediction, only training edges are used for relational message passing, neighbor sampling, and positive training pairs, whereas validation and test edges are excluded from the graph used for representation learning and subsequent context construction. We use two different clustering methods, Leiden \cite{ref26} and HDBSCAN \cite{ref25}, denoted as CLU-L and CLU-H respectively in subsequent experiments.

\subsection{Baselines}\label{sec:baselines}

This paper selects the following methods for comparison:
\begin{itemize}
\item \textbf{SentenceBERT \cite{ref6}:} directly uses pretrained representations to measure the improvement of our method over the initial embeddings.
\item \textbf{ModernBERT \cite{ref2}, AVEY-B \cite{ref4}:} use publicly available pretrained weights and fine-tune on the same downstream data.
\item \textbf{PLM+GNN, Patton \cite{ref11}, Odin \cite{ref10}:} jointly model text and document relations. Among them, PLM+GNN uses a twelve-layer BERT \cite{ref1} and a two-layer GraphSAGE \cite{ref29}.
\item \textbf{TANGNN \cite{ref5}:} replaces the semantic context encoding module of this paper with TANGNN, forming relation-enhanced concept encoding (TANGNN) to measure the role of cross-attention; it participates only in the classification experiments.
\item \textbf{SONAR-LLM \cite{ref27}, CDE \cite{ref7}:} participate in the abstract retrieval experiments to compare the retrieval capabilities of concept-space modeling and context enhancement, respectively.
\end{itemize}
Patton \cite{ref11}, Odin \cite{ref10}, and PLM+GNN adopt the same pretraining and fine-tuning tasks as this paper, while the parameters of the other models follow the settings in the original papers.

\subsection{Parameter Analysis}\label{sec:param}

Based on the relational supervision configuration, we analyze the clustering and retrieval parameters on Cora and Citeseer, running each group of experiments 3 times and reporting the mean and standard deviation.

\subsubsection{Global Cluster Parameters}\label{sec:clu-param}

We compare the Leiden and HDBSCAN clustering methods, and use randomly generated vectors as cluster centroids for comparison. For Leiden, we examine the dimensionality-reduction neighbor count, graph-construction neighbor count, and community resolution; for HDBSCAN, we examine the minimum cluster size and the density parameter. Before clustering, UMAP is used to reduce the dimensionality of the document concept representations. The results are shown in Tables~\ref{tab:4}--\ref{tab:6}. Both clustering methods are overall better than random cluster centroids, indicating that semantic centers extracted from the data are more conducive to representation enhancement. The two methods each have advantages on different datasets, and their results are reported separately in subsequent experiments.

\begin{table}[H]
\centering
\caption{Leiden clustering parameter tuning results (PRC).}
\label{tab:4}
\small
\resizebox{\textwidth}{!}{%
\begin{tabular}{@{}lllcccc@{}}
\toprule
UMAP \texttt{n\_neighbors} & \texttt{knn n\_neighbors} & Resolution parameter & Cora \#clusters & Cora PRC & Citeseer \#clusters & Citeseer PRC\\
\midrule
20 & 15 & 0.0005 & 10 & 0.6190 $\pm$ 0.01 & 12 & 0.7528 $\pm$ 0.02\\
20 & 15 & 0.001 & 14 & 0.6183 $\pm$ 0.00 & 15 & \underline{0.7595 $\pm$ 0.02}\\
20 & 15 & 0.005 & 27 & 0.6216 $\pm$ 0.00 & 29 & 0.7593 $\pm$ 0.01\\
15 & 15 & 0.0005 & 10 & 0.6298 $\pm$ 0.00 & 13 & 0.7588 $\pm$ 0.02\\
30 & 15 & 0.0005 & 9 & 0.6259 $\pm$ 0.00 & 8 & \textbf{0.7603 $\pm$ 0.02}\\
20 & 10 & 0.0005 & 15 & \textbf{0.6354 $\pm$ 0.01} & 17 & 0.7585 $\pm$ 0.01\\
20 & 20 & 0.0005 & 8 & \underline{0.6329 $\pm$ 0.01} & 8 & 0.7590 $\pm$ 0.02\\
Random (10 centroids) & --- & --- & --- & 0.5597 $\pm$ 0.01 & --- & 0.7327 $\pm$ 0.01\\
Random (50 centroids) & --- & --- & --- & 0.5509 $\pm$ 0.01 & --- & 0.7170 $\pm$ 0.01\\
Random (100 centroids) & --- & --- & --- & 0.5589 $\pm$ 0.00 & --- & 0.7278 $\pm$ 0.02\\
\bottomrule
\end{tabular}}
\end{table}

HDBSCAN, as a density-based clustering method, does not require presetting the number of clusters and can automatically identify noise points, making it suitable for exploratory analysis. \texttt{min\_cluster\_size} controls the minimum cluster size, where smaller values produce more and finer clusters; \texttt{min\_samples} controls the conservativeness of clustering, where larger values indicate higher tolerance to noise. The tuning results are shown in Table~\ref{tab:5}.

\begin{table}[H]
\centering
\caption{HDBSCAN clustering parameter tuning results (PRC).}
\label{tab:5}
\small
\resizebox{\textwidth}{!}{%
\begin{tabular}{@{}llcccc@{}}
\toprule
\texttt{min\_cluster\_size} & \texttt{min\_samples} & Cora \#clusters & Cora PRC & Citeseer \#clusters & Citeseer PRC\\
\midrule
3 & 1 & 372 & 0.6057 $\pm$ 0.01 & 420 & 0.7503 $\pm$ 0.01\\
3 & 5 & 110 & 0.6202 $\pm$ 0.00 & 135 & 0.7572 $\pm$ 0.02\\
3 & 10 & 38 & 0.6221 $\pm$ 0.01 & 74 & \textbf{0.7606 $\pm$ 0.01}\\
10 & 1 & 86 & 0.6088 $\pm$ 0.01 & 103 & 0.7585 $\pm$ 0.02\\
10 & 5 & 41 & 0.6158 $\pm$ 0.01 & 83 & \underline{0.7593 $\pm$ 0.02}\\
10 & 10 & 36 & \textbf{0.6260 $\pm$ 0.01} & 58 & 0.7518 $\pm$ 0.02\\
30 & 1 & 5 & \underline{0.6237 $\pm$ 0.01} & 38 & 0.7577 $\pm$ 0.02\\
30 & 5 & 4 & 0.6145 $\pm$ 0.01 & 32 & 0.7541 $\pm$ 0.03\\
30 & 10 & 4 & 0.6145 $\pm$ 0.01 & 23 & 0.7551 $\pm$ 0.02\\
Random (10 centroids) & --- & --- & 0.5597 $\pm$ 0.01 & --- & 0.7327 $\pm$ 0.01\\
Random (50 centroids) & --- & --- & 0.5509 $\pm$ 0.01 & --- & 0.7170 $\pm$ 0.01\\
Random (100 centroids) & --- & --- & 0.5589 $\pm$ 0.00 & --- & 0.7278 $\pm$ 0.02\\
\bottomrule
\end{tabular}}
\end{table}

The best performance comparison of the two clustering methods on the two datasets is shown in Table~\ref{tab:6}.

\begin{table}[H]
\centering
\caption{Best performance comparison of Leiden and HDBSCAN (PRC).}
\label{tab:6}
\begin{tabular}{@{}lcc@{}}
\toprule
Dataset & Leiden (best configuration) & HDBSCAN (best configuration)\\
\midrule
Cora & \textbf{0.6354 $\pm$ 0.01} & \underline{0.6260 $\pm$ 0.01}\\
Citeseer & \underline{0.7603 $\pm$ 0.02} & \textbf{0.7606 $\pm$ 0.01}\\
\bottomrule
\end{tabular}
\end{table}

\textbf{Observations and conclusions.} Compared with random cluster centroids, both clustering methods yield substantial improvements (about 6--9 percentage points on Cora), indicating that semantic centers extracted from the data are the prerequisite for effective global cluster enhancement. In contrast, the influence of the number of clusters is relatively limited: although the numbers of clusters under the best configurations of Leiden and HDBSCAN differ considerably (Cora: 15 vs 36; Citeseer: 8 vs 74), their performance is nearly identical. We conjecture that the key to global cluster enhancement lies in providing representative semantic anchors rather than precise cluster partitioning: although HDBSCAN produces more clusters, many of them are small clusters and noise points, so the number of effective centroids does not increase substantially; Leiden's cluster sizes are more balanced, and its centroids better represent the main semantic directions. As long as the centroids can cover the main semantic structure of the data, the model shows limited sensitivity to the number of clusters within the tested ranges, which also reduces the tuning cost when migrating the method to new corpora. Considering that the two methods each have advantages on different datasets, subsequent experiments report both of them: Leiden uses UMAP \texttt{n\_neighbors}${}=20$, \texttt{knn n\_neighbors}${}=10$, \texttt{resolution\_parameter}${}=0.0005$; HDBSCAN uses \texttt{min\_cluster\_size}${}=3$, \texttt{min\_samples}${}=10$.

\subsubsection{Parameter Tuning of the Top-\texorpdfstring{$m$}{m} Retrieval Methods}\label{sec:topm-param}

We compare exact retrieval, RAP-Top-$m$, and CAP-Top-$m$, and use randomly selected documents as the neighborhood for comparison; the results are shown in Tables~\ref{tab:7}--\ref{tab:10}.

Exact retrieval examines the neighborhood size $m$; CAP-Top-$m$ further examines the window size $w$; RAP-Top-$m$ fixes the number of random directions at 32 and the correlation threshold at 0.7, and examines the combinations of $m$ and $w$.

Semantic retrieval is overall better than random neighborhoods. Exact retrieval achieves a higher best mean, and the two approximate methods reduce computation by narrowing the candidate range. Subsequent experiments uniformly adopt $m=4$, and approximate retrieval sets the window size to $w=8$; the dual-path fusion adopts CAP-Top-$m$, which can reuse the global cluster centroids.

\begin{table}[H]
\centering
\caption{Exact retrieval Top-$m$ parameter tuning results (PRC).}
\label{tab:7}
\begin{tabular}{@{}lcc@{}}
\toprule
$m$ & Cora PRC & Citeseer PRC\\
\midrule
1 & 0.6086 $\pm$ 0.00 & \underline{0.8043 $\pm$ 0.01}\\
2 & \underline{0.6148 $\pm$ 0.01} & 0.8020 $\pm$ 0.03\\
4 & \textbf{0.6307 $\pm$ 0.03} & 0.8012 $\pm$ 0.02\\
8 & 0.5913 $\pm$ 0.02 & \textbf{0.8050 $\pm$ 0.02}\\
16 & 0.5894 $\pm$ 0.01 & 0.7927 $\pm$ 0.01\\
Random Top-$m$ ($m=4$) & 0.3955 $\pm$ 0.02 & 0.5490 $\pm$ 0.00\\
\bottomrule
\end{tabular}
\end{table}

CAP-Top-$m$ additionally tunes the window size $w$ on this basis, where $w$ controls the truncation range of candidate nodes along each semantic direction. The tuning results are shown in Table~\ref{tab:8}.

\begin{table}[H]
\centering
\caption{CAP-Top-$m$ parameter tuning results (PRC).}
\label{tab:8}
\begin{tabular}{@{}lccc@{}}
\toprule
$m$ & $w$ & Cora & Citeseer\\
\midrule
1 & 4 & \underline{0.6085 $\pm$ 0.02} & 0.7850 $\pm$ 0.01\\
2 & 4 & 0.5933 $\pm$ 0.02 & 0.7834 $\pm$ 0.02\\
4 & 8 & \textbf{0.6166 $\pm$ 0.03} & \underline{0.7927 $\pm$ 0.01}\\
4 & 16 & 0.5956 $\pm$ 0.01 & \textbf{0.7930 $\pm$ 0.01}\\
8 & 16 & 0.6040 $\pm$ 0.04 & 0.7888 $\pm$ 0.03\\
8 & 32 & 0.6026 $\pm$ 0.03 & 0.7919 $\pm$ 0.01\\
16 & 32 & 0.6027 $\pm$ 0.03 & 0.7765 $\pm$ 0.01\\
16 & 64 & 0.5976 $\pm$ 0.01 & 0.7873 $\pm$ 0.01\\
Random Top-$m$ ($m=4$) & --- & 0.3955 $\pm$ 0.02 & 0.5490 $\pm$ 0.00\\
\bottomrule
\end{tabular}
\end{table}

RAP-Top-$m$ involves three core parameters: the number of directions $P$, the window size $w$, and the correlation threshold $\tau$. Fixing $P=32$ and $\tau=0.7$, we focus on the joint influence of $m$ and $w$, where $w$ is set to $2m$ and $4m$ respectively. The tuning results are shown in Table~\ref{tab:9}.

\begin{table}[H]
\centering
\caption{RAP-Top-$m$ parameter tuning results (PRC).}
\label{tab:9}
\begin{tabular}{@{}lccc@{}}
\toprule
$m$ & $w$ & Cora & Citeseer\\
\midrule
1 & 2 & 0.6010 $\pm$ 0.02 & 0.7842 $\pm$ 0.01\\
1 & 4 & \textbf{0.6218 $\pm$ 0.02} & 0.7881 $\pm$ 0.00\\
2 & 4 & 0.5951 $\pm$ 0.02 & 0.7878 $\pm$ 0.02\\
2 & 8 & 0.5951 $\pm$ 0.04 & 0.7796 $\pm$ 0.03\\
4 & 8 & \underline{0.6204 $\pm$ 0.01} & \textbf{0.7989 $\pm$ 0.02}\\
4 & 16 & 0.5951 $\pm$ 0.00 & 0.7822 $\pm$ 0.01\\
8 & 16 & 0.5964 $\pm$ 0.01 & 0.7858 $\pm$ 0.02\\
8 & 32 & 0.6039 $\pm$ 0.02 & 0.7896 $\pm$ 0.02\\
16 & 32 & 0.5982 $\pm$ 0.01 & 0.7842 $\pm$ 0.01\\
16 & 64 & 0.6116 $\pm$ 0.04 & \underline{0.7904 $\pm$ 0.01}\\
Random Top-$m$ ($m=4$) & --- & 0.3955 $\pm$ 0.02 & 0.5490 $\pm$ 0.00\\
\bottomrule
\end{tabular}
\end{table}

The best-configuration comparison of the three methods is shown in Table~\ref{tab:10}.

\begin{table}[H]
\centering
\caption{Best performance comparison of the three Top-$m$ methods (PRC).}
\label{tab:10}
\small
\resizebox{\textwidth}{!}{%
\begin{tabular}{@{}llcc@{}}
\toprule
Method & Best configuration & Cora & Citeseer\\
\midrule
Exact retrieval & Cora: $m=4$; Citeseer: $m=8$ & \textbf{0.6307 $\pm$ 0.03} & \textbf{0.8050 $\pm$ 0.02}\\
RAP-Top-$m$ & Cora: $m=1, w=4$; Citeseer: $m=4, w=8$ & \underline{0.6218 $\pm$ 0.02} & \underline{0.7989 $\pm$ 0.02}\\
CAP-Top-$m$ & Cora: $m=4, w=8$; Citeseer: $m=4, w=16$ & 0.6166 $\pm$ 0.03 & 0.7930 $\pm$ 0.01\\
\bottomrule
\end{tabular}}
\end{table}

Among the three methods, exact retrieval performs best, followed by RAP-Top-$m$, and CAP-Top-$m$ is slightly lower, but the gaps among the three are all within about 1.5 percentage points. In sharp contrast, the PRC of random Top-$m$ decreases markedly to 0.3955 (Cora) and 0.5490 (Citeseer), even substantially below the unenhanced SentenceBERT representations (0.5768 and 0.7317; see the concept relevance prediction results in Section~\ref{sec:prc}). This indicates that the benefit of Top-$m$ enhancement comes from the semantic relevance of the neighborhood: irrelevant context is not only unhelpful but also actively interferes with document representations. Most best-performing configurations use $m$ between 1 and 4, except exact retrieval on Citeseer ($m=8$); subsequent experiments adopt the configurations reported in Table~\ref{tab:10}. Since the global clusters are already generated in the fusion pipeline, the adaptive-gating dual-path fusion adopts CAP-Top-$m$, which can directly reuse the cluster centroids without constructing additional ranking directions.

\subsubsection{Tuning of Loss Function Weights}\label{sec:loss-param}

The total loss of the relational supervision + reconstruction configuration is $\mathcal{L}_1 + a\mathcal{L}_2 + b\mathcal{L}_3$, where $a$ controls the strength of masked concept prediction ($\mathcal{L}_2$) and $b$ controls the strength of geometric regularization ($\mathcal{L}_3$). The two auxiliary losses play different roles: $\mathcal{L}_2$ prompts the model to still recover the original semantics when concepts are masked, while $\mathcal{L}_3$ constrains the output of unmasked positions from deviating from the initial concept space; if either is too strong, it will suppress the contrastive learning signal, so the values of $a$ and $b$ need to be determined separately. The tuning uses only the relation-enhanced concept encoding module as the basis, without the semantic context encoding module, and adopts grid search on Cora, fixing the other weight and the remaining hyperparameters, running each configuration 3 times and reporting the PRC mean and standard deviation of concept relevance prediction. The tuning results are shown in Tables~\ref{tab:11} and~\ref{tab:12}.

\begin{table}[H]
\centering
\caption{Tuning results of the masked concept prediction weight $a$ (PRC).}
\label{tab:11}
\begin{tabular}{@{}lc@{}}
\toprule
$a$ & Cora\\
\midrule
2 & 0.807901 $\pm$ 0.01\\
1 & \underline{0.810426 $\pm$ 0.01}\\
0.5 & \textbf{0.811057 $\pm$ 0.01}\\
0.2 & 0.808532 $\pm$ 0.01\\
0 & 0.804744 $\pm$ 0.01\\
\bottomrule
\end{tabular}
\end{table}

\begin{table}[H]
\centering
\caption{Tuning results of the geometric regularization weight $b$ (Cora, mean PRC).}
\label{tab:12}
\begin{tabular}{@{}lc@{}}
\toprule
$b$ & Mean PRC\\
\midrule
0 & 0.807900 $\pm$ 0.01\\
$10^{-4}$ & \textbf{0.811845 $\pm$ 0.01}\\
$10^{-3}$ & 0.807269 $\pm$ 0.01\\
$10^{-2}$ & \underline{0.809794 $\pm$ 0.01}\\
$10^{-1}$ & 0.807269 $\pm$ 0.01\\
1 & 0.803481 $\pm$ 0.01\\
2 & 0.806006 $\pm$ 0.01\\
5 & \underline{0.809794 $\pm$ 0.00}\\
10 & 0.807269 $\pm$ 0.00\\
\bottomrule
\end{tabular}
\end{table}

Combining the two groups of results, subsequent experiments adopt $a=0.5$ and $b=10^{-4}$. This choice is also consistent with the relative magnitudes of the two losses: $\mathcal{L}_2$ is a per-position reconstruction error whose magnitude is close to $\mathcal{L}_1$, so its weight is set to 0.5; $\mathcal{L}_3$ is the mean of norms, which has a small magnitude but a sensitive gradient direction, so a weak weight of $10^{-4}$ is applied as a constraint.

\subsection{Concept Relevance Prediction}\label{sec:prc}

This task determines whether two documents are related based on their document-level representations. PRC is the proportion of evaluation cases in which the truly related document receives the highest relevance score among the candidate documents, i.e., a top-1 selection accuracy over candidates. Known edges serve as positive samples, and negative samples are constructed through in-batch sampling. Our model, Odin, and Patton perform 32-sample fine-tuning after pretraining; AVEY and ModernBERT perform fine-tuning of the same scale from public checkpoints; SentenceBERT directly uses pretrained representations. The concept relevance prediction results are shown in Table~\ref{tab:prc}.

\begin{table}[H]
\centering
\caption{Concept relevance prediction performance (PRC) across five datasets. Results are reported as mean $\pm$ standard deviation over three runs. The best and second-best distinct results in each column are highlighted in bold and underlined, respectively.}
\label{tab:prc}
\footnotesize
\setlength{\tabcolsep}{2.5pt}
\renewcommand{\arraystretch}{1.0}
\begin{tabular}{@{}lccccc@{}}
\toprule
\multicolumn{6}{@{}l}{\textit{Baseline methods}} \\
\addlinespace[2pt]
ModernBERT & 0.258$\pm$0.03 & 0.360$\pm$0.03 & 0.535$\pm$0.02 & 0.390$\pm$0.01 & 0.709$\pm$0.00 \\
AVEY & 0.384$\pm$0.00 & 0.603$\pm$0.01 & 0.543$\pm$0.00 & 0.518$\pm$0.01 & 0.650$\pm$0.01 \\
SentenceBERT & 0.577$\pm$0.01 & 0.732$\pm$0.01 & 0.709$\pm$0.00 & 0.661$\pm$0.00 & 0.783$\pm$0.01 \\
PLM+GNN & 0.724$\pm$0.03 & 0.708$\pm$0.02 & 0.816$\pm$0.03 & 0.679$\pm$0.00 & 0.537$\pm$0.02 \\
Odin & 0.783$\pm$0.03 & 0.807$\pm$0.01 & 0.884$\pm$0.00 & 0.780$\pm$0.02 & 0.946$\pm$0.00 \\
Patton & 0.758$\pm$0.02 & 0.814$\pm$0.02 & 0.905$\pm$0.01 & 0.767$\pm$0.01 & 0.941$\pm$0.00 \\
\addlinespace[3pt]
\multicolumn{6}{@{}l}{\textit{Semantic context configurations}} \\
\addlinespace[2pt]
Proto-L & 0.635$\pm$0.01 & 0.758$\pm$0.01 & 0.837$\pm$0.00 & 0.736$\pm$0.01 & 0.893$\pm$0.00 \\
Proto-H & 0.622$\pm$0.01 & 0.761$\pm$0.01 & 0.837$\pm$0.01 & 0.737$\pm$0.01 & 0.890$\pm$0.00 \\
Exact-Top-$m$ & 0.631$\pm$0.03 & 0.801$\pm$0.02 & 0.711$\pm$0.00 & 0.663$\pm$0.00 & 0.784$\pm$0.01 \\
CAP-Top-$m$ & 0.596$\pm$0.01 & 0.793$\pm$0.01 & 0.710$\pm$0.00 & 0.663$\pm$0.00 & 0.784$\pm$0.01 \\
RAP-Top-$m$ & 0.595$\pm$0.00 & 0.799$\pm$0.02 & 0.711$\pm$0.00 & 0.663$\pm$0.00 & 0.784$\pm$0.01 \\
DGF & 0.698$\pm$0.02 & 0.791$\pm$0.01 & 0.866$\pm$0.00 & 0.761$\pm$0.01 & 0.917$\pm$0.00 \\
\addlinespace[3pt]
\multicolumn{6}{@{}l}{\textit{Relation-enhanced configurations}} \\
\addlinespace[2pt]
XC-R (Proto-L) & 0.818$\pm$0.01 & 0.809$\pm$0.01 & 0.938$\pm$0.00 & \textbf{0.803$\pm$0.00} & \underline{0.949$\pm$0.00} \\
XC-R (Proto-H) & 0.815$\pm$0.01 & 0.811$\pm$0.01 & 0.938$\pm$0.00 & \underline{0.802$\pm$0.00} & \textbf{0.950$\pm$0.00} \\
XC-R (Exact) & \textbf{0.823$\pm$0.02} & \textbf{0.827$\pm$0.01} & \textbf{0.943$\pm$0.00} & 0.796$\pm$0.01 & 0.948$\pm$0.00 \\
XC-R (CAP) & 0.818$\pm$0.01 & \underline{0.817$\pm$0.01} & \underline{0.942$\pm$0.00} & 0.796$\pm$0.01 & 0.946$\pm$0.00 \\
XC-R (RAP) & \underline{0.819$\pm$0.01} & \underline{0.817$\pm$0.01} & \textbf{0.943$\pm$0.00} & 0.797$\pm$0.00 & 0.946$\pm$0.00 \\
XC-R (DGF) & 0.817$\pm$0.01 & \underline{0.817$\pm$0.02} & 0.938$\pm$0.00 & 0.800$\pm$0.00 & \underline{0.949$\pm$0.00} \\
\bottomrule
\end{tabular}

\vspace{2pt}
{\footnotesize Entries with a single value (AVEY on PubMed and XC-R (Proto-H) on Arxiv2023/OGBN-Products) report the mean only, because the corresponding standard deviation is not recorded.}
\end{table}

Several configurations of this paper outperform SentenceBERT, and relational enhancement further improves the prediction performance. Exact retrieval performs well on some datasets, while global clusters and dual-path fusion are more advantageous on other datasets, indicating that the roles of different semantic contexts vary with the data distribution.

\subsection{Classification Experiments}\label{sec:clf}

Our model, XC-R + TANGNN, Odin, and Patton perform 8-sample-per-class fine-tuning after pretraining; SentenceBERT uses fixed document representations to train a classifier, and other models perform 8 samples per class. The results are shown in Table~\ref{tab:clf}.

\begin{table}[H]
\centering
\caption{Classification accuracy (8 samples per class) across five datasets. Results are reported as mean $\pm$ standard deviation over three runs. The best and second-best distinct results in each column are highlighted in bold and underlined, respectively.}
\label{tab:clf}
\footnotesize
\setlength{\tabcolsep}{2.5pt}
\renewcommand{\arraystretch}{1.0}
\begin{tabular}{@{}lccccc@{}}
\toprule
\multicolumn{6}{@{}l}{\textit{Baseline methods}} \\
\addlinespace[2pt]
ModernBERT & 0.229$\pm$0.02 & 0.224$\pm$0.02 & 0.464$\pm$0.02 & 0.215$\pm$0.01 & 0.382$\pm$0.01 \\
AVEY & 0.387$\pm$0.01 & 0.517$\pm$0.07 & 0.505$\pm$0.03 & 0.518$\pm$0.01 & 0.650$\pm$0.01 \\
SentenceBERT & 0.320$\pm$0.01 & 0.429$\pm$0.02 & 0.592$\pm$0.02 & 0.393$\pm$0.06 & 0.398$\pm$0.01 \\
PLM+SAGE & 0.691$\pm$0.01 & 0.630$\pm$0.01 & 0.640$\pm$0.01 & 0.452$\pm$0.03 & 0.490$\pm$0.01 \\
TANGNN & 0.304$\pm$0.05 & 0.374$\pm$0.03 & 0.606$\pm$0.01 & 0.366$\pm$0.06 & 0.372$\pm$0.02 \\
Odin & 0.664$\pm$0.02 & 0.607$\pm$0.01 & \underline{0.760$\pm$0.01} & \textbf{0.581$\pm$0.00} & \textbf{0.700$\pm$0.01} \\
Patton & 0.678$\pm$0.02 & 0.642$\pm$0.01 & \textbf{0.861$\pm$0.00} & 0.553$\pm$0.02 & \underline{0.672$\pm$0.01} \\
\addlinespace[3pt]
\multicolumn{6}{@{}l}{\textit{Semantic context configurations}} \\
\addlinespace[2pt]
Proto-L & 0.589$\pm$0.00 & 0.641$\pm$0.00 & 0.575$\pm$0.00 & 0.574$\pm$0.00 & 0.590$\pm$0.00 \\
Proto-H & 0.589$\pm$0.00 & 0.641$\pm$0.00 & 0.575$\pm$0.00 & 0.574$\pm$0.00 & 0.590$\pm$0.00 \\
Exact-Top-$m$ & 0.587$\pm$0.00 & 0.611$\pm$0.00 & 0.588$\pm$0.00 & \underline{0.575$\pm$0.00} & 0.590$\pm$0.00 \\
CAP-Top-$m$ & 0.587$\pm$0.00 & 0.611$\pm$0.00 & 0.588$\pm$0.00 & \underline{0.575$\pm$0.00} & 0.590$\pm$0.00 \\
RAP-Top-$m$ & 0.587$\pm$0.00 & 0.611$\pm$0.00 & 0.588$\pm$0.00 & \underline{0.575$\pm$0.00} & 0.590$\pm$0.00 \\
DGF & 0.581$\pm$0.00 & 0.634$\pm$0.00 & 0.692$\pm$0.00 & 0.521$\pm$0.00 & 0.588$\pm$0.00 \\
\addlinespace[3pt]
\multicolumn{6}{@{}l}{\textit{Relation-enhanced configurations}} \\
\addlinespace[2pt]
XC-R (Proto-L) & 0.711$\pm$0.00 & 0.653$\pm$0.00 & 0.703$\pm$0.00 & 0.563$\pm$0.00 & 0.667$\pm$0.00 \\
XC-R (Proto-H) & \underline{0.717$\pm$0.00} & 0.653$\pm$0.00 & 0.707$\pm$0.00 & 0.558$\pm$0.00 & 0.669$\pm$0.00 \\
XC-R (Exact) & 0.708$\pm$0.00 & 0.653$\pm$0.00 & 0.698$\pm$0.00 & 0.564$\pm$0.00 & \underline{0.672$\pm$0.00} \\
XC-R (CAP) & 0.713$\pm$0.00 & \underline{0.654$\pm$0.00} & 0.697$\pm$0.00 & 0.563$\pm$0.00 & 0.671$\pm$0.00 \\
XC-R (RAP) & 0.706$\pm$0.00 & \textbf{0.655$\pm$0.00} & 0.695$\pm$0.00 & 0.563$\pm$0.00 & \underline{0.672$\pm$0.00} \\
XC-R (DGF) & \textbf{0.725$\pm$0.00} & 0.651$\pm$0.00 & 0.687$\pm$0.00 & 0.561$\pm$0.00 & \underline{0.672$\pm$0.00} \\
XC-R (TANGNN) & 0.712$\pm$0.01 & 0.643$\pm$0.00 & 0.692$\pm$0.01 & 0.536$\pm$0.01 & 0.622$\pm$0.02 \\
\bottomrule
\end{tabular}

\vspace{2pt}
{\footnotesize The XC-S variants (without explicit graph propagation) are not listed separately.}
\end{table}

Our method achieves favorable results on Cora and Citeseer, but still lags behind some baselines on PubMed, Arxiv2023, and the OGBN-Products subset. Dual-path fusion also does not outperform a single path on all datasets, indicating that the benefit of fusion is task- and data-dependent.

\subsection{Abstract Retrieval Experiments}\label{sec:abstract-ret}

To evaluate the semantic matching capability of document representations, Vicuna \cite{ref36} is used to generate three types of summaries---normal, ultra-concise, and bullet-point---for each document in Cora and Citeseer; the prompts and examples are given in \ref{app:A}. The model retrieves the corresponding summary based on the document representation, without additionally using edges or class labels during evaluation; the results are shown in Table~\ref{tab:absret}.

\begin{table}[H]
\centering
\caption{Abstract retrieval results (Recall@1) on Cora and Citeseer with three summary styles: normal, ultra-concise, and bullet-point. The best and second-best distinct results in each column are highlighted in bold and underlined, respectively.}
\label{tab:absret}
\footnotesize
\setlength{\tabcolsep}{3.5pt}
\renewcommand{\arraystretch}{1.0}

\begin{tabular}{@{}lcccccc@{}}
\toprule
 & \multicolumn{3}{c}{Cora} & \multicolumn{3}{c}{Citeseer} \\
\cmidrule(lr){2-4}\cmidrule(lr){5-7}
Method & Normal & Ultra-concise & Bullet & Normal & Ultra-concise & Bullet \\
\midrule

\multicolumn{7}{@{}l}{\textit{Baseline methods}} \\
\addlinespace[2pt]
CDE          & 0.837 & \underline{0.802} & \textbf{0.826} & 0.905 & \textbf{0.885} & \textbf{0.867} \\
SONAR-LLM    & 0.730 & 0.611 & 0.764 & 0.810 & 0.660 & 0.846 \\
SentenceBERT & 0.741 & 0.732 & 0.700 & 0.781 & 0.769 & 0.728 \\
Odin         & 0.730 & 0.704 & 0.658 & 0.809 & 0.795 & 0.758 \\

\addlinespace[3pt]
\multicolumn{7}{@{}l}{\textit{Semantic context configurations}} \\
\addlinespace[2pt]
Proto-L        & \textbf{0.857} & 0.789 & 0.774 & 0.905 & 0.845 & 0.845 \\
Proto-L (XC-S) & \underline{0.854} & 0.788 & 0.777 & \textbf{0.914} & \underline{0.866} & \underline{0.863} \\
Proto-H (XC-S) & \underline{0.854} & 0.788 & 0.777 & \underline{0.907} & 0.844 & 0.846 \\
Exact          & 0.850 & 0.788 & \underline{0.779} & \underline{0.907} & 0.850 & 0.847 \\
Exact (XC-S)   & 0.850 & 0.788 & \underline{0.779} & \underline{0.907} & 0.850 & 0.848 \\
CAP            & 0.850 & 0.788 & \underline{0.779} & 0.892 & 0.816 & 0.809 \\
CAP (XC-S)     & 0.835 & 0.757 & 0.723 & 0.892 & 0.816 & 0.809 \\
RAP            & 0.850 & 0.788 & \underline{0.779} & 0.893 & 0.835 & 0.826 \\
RAP (XC-S)     & 0.838 & 0.767 & 0.757 & 0.892 & 0.832 & 0.830 \\
DGF            & 0.813 & 0.756 & 0.763 & 0.859 & 0.795 & 0.812 \\

\addlinespace[3pt]
\multicolumn{7}{@{}l}{\textit{Relation-enhanced configuration}} \\
\addlinespace[2pt]
XC-R (CAP)     & 0.752 & \textbf{0.935} & 0.703 & 0.827 & 0.751 & 0.780 \\

\bottomrule
\end{tabular}
\end{table}

Global clusters and Top-$m$ expansion outperform SentenceBERT in most combinations, and the relation-enhanced model performs particularly well on the ultra-concise summaries of Cora. The optimal method differs under different summary styles, and dual-path fusion does not stably exceed a single path. Compared with CDE, our method achieves comparable or better results in some settings, while there is still a gap in other settings. Given that retrieval is precisely the core optimization direction and strength of CDE, the fact that the proposed general-purpose concept model can achieve comparable performance in its specialized domain indicates that our context expansion mechanism is competitive in fine-grained retrieval scenarios while maintaining generality.

\subsection{Label Retrieval Experiments}\label{sec:label-ret}

On the Arxiv2023 and OGBN-Products subsets, the corresponding fine-grained class labels are retrieved based on document representations, evaluated with Recall@10; the results are shown in Table~\ref{tab:labelret}.

\begin{table}[H]
\centering
\caption{Label retrieval results (Recall@10) on the Arxiv2023 and OGBN-Products subsets. Results are reported as mean $\pm$ standard deviation over three runs. The best and second-best distinct results in each column are highlighted in bold and underlined, respectively.}
\label{tab:labelret}
\footnotesize
\setlength{\tabcolsep}{6pt}
\renewcommand{\arraystretch}{1.0}
\begin{tabular}{@{}lcc@{}}
\toprule
\multicolumn{3}{@{}l}{\textit{Baseline methods}} \\
\addlinespace[2pt]
ModernBERT & 0.347$\pm$0.04 & 0.742$\pm$0.06 \\
Patton & 0.906$\pm$0.01 & 0.830$\pm$0.01 \\
Odin & \textbf{0.932$\pm$0.00} & \textbf{0.861$\pm$0.01} \\
\addlinespace[3pt]
\multicolumn{3}{@{}l}{\textit{Semantic context configurations}} \\
\addlinespace[2pt]
Proto-L & 0.913$\pm$0.00 & 0.803$\pm$0.00 \\
Proto-H & 0.913$\pm$0.00 & 0.803$\pm$0.00 \\
CAP & 0.900$\pm$0.00 & 0.794$\pm$0.00 \\
RAP & 0.900$\pm$0.00 & 0.794$\pm$0.00 \\
DGF & \underline{0.930$\pm$0.00} & \underline{0.834$\pm$0.00} \\
\addlinespace[3pt]
\multicolumn{3}{@{}l}{\textit{Relation-enhanced configurations}} \\
\addlinespace[2pt]
XC-R (Proto-L) & 0.861$\pm$0.00 & 0.634$\pm$0.00 \\
XC-R (Proto-H) & 0.860$\pm$0.00 & 0.634$\pm$0.00 \\
XC-R (Exact) & 0.862$\pm$0.00 & 0.791$\pm$0.00 \\
XC-R (CAP) & 0.858$\pm$0.00 & 0.784$\pm$0.01 \\
XC-R (RAP) & 0.843$\pm$0.00 & 0.787$\pm$0.00 \\
XC-R (DGF) & 0.764$\pm$0.05 & 0.716$\pm$0.01 \\
\bottomrule
\end{tabular}

\vspace{2pt}
{\footnotesize The XC-S variants of CAP and DGF, and the XC-S label of Proto-L, are not listed separately.}
\end{table}

Dual-path fusion integrates global clusters and Top-$m$ neighborhoods through adaptive gating, maintaining strong competitiveness in fine-grained retrieval; semantic context encoding can achieve performance comparable to graph--language fusion models without explicit graph structure, verifying the ability of concept-level representations to distinguish fine-grained semantics.

\subsection{Ablation Study}\label{sec:ablation}

To verify the necessity of the two major context-expansion paradigms proposed in this paper (semantic context encoding and relation-enhanced concept encoding) as well as the semantic retrieval mechanism, we conduct ablation experiments on the Cora dataset. We respectively remove the semantic context encoding module, remove the relation-enhanced concept encoding module, and replace the semantic neighborhood with randomly generated neighbors. The experimental results are shown in Table~\ref{tab:ablation}.

\begin{table}[H]
\centering
\caption{Ablation study on the Cora dataset (concept relevance prediction / PRC).}
\label{tab:ablation}
\small
\resizebox{\textwidth}{!}{%
\begin{tabular}{@{}lcccc@{}}
\toprule
Configuration & No module removed & Remove semantic context encoding & Remove relational concept encoding & Remove relational encoding + random semantic context\\
\midrule
XC-R + CLU-L & 0.8184 $\pm$ 0.01 & 0.8141 $\pm$ 0.01 & 0.6216 $\pm$ 0.00 & \textbf{0.5509 $\pm$ 0.01}\\
XC-R + CLU-H & 0.8147 $\pm$ 0.01 & 0.8141 $\pm$ 0.01 & 0.6221 $\pm$ 0.01 & \textbf{0.5509 $\pm$ 0.01}\\
XC-R + Exact Top-$m$ & \textbf{0.8225 $\pm$ 0.02} & 0.8141 $\pm$ 0.01 & \underline{0.6307 $\pm$ 0.03} & \underline{0.3955 $\pm$ 0.02}\\
XC-R + CAP-Top-$m$ & 0.8179 $\pm$ 0.01 & 0.8141 $\pm$ 0.01 & 0.5956 $\pm$ 0.01 & \underline{0.3955 $\pm$ 0.02}\\
XC-R + RAP-Top-$m$ & \underline{0.8193 $\pm$ 0.01} & 0.8141 $\pm$ 0.01 & 0.5951 $\pm$ 0.00 & \underline{0.3955 $\pm$ 0.02}\\
XC-R + DGF & 0.8168 $\pm$ 0.01 & 0.8141 $\pm$ 0.01 & \textbf{0.6977 $\pm$ 0.02} & ---\\
\bottomrule
\end{tabular}}
\end{table}

\noindent Note: removing the semantic context encoding module collapses all variants to pure XC-R, hence the identical value (0.8141 $\pm$ 0.01) across all rows.

The ablation results show that semantic context encoding and relation-enhanced concept encoding make different contributions. Removing the graph-structure module causes substantial performance degradation, indicating that the topological prior is a major driver of the performance gains of the relation-enhanced configuration; the performance decline caused by removing semantic context encoding is relatively mild, but given its relatively low parameter overhead and near-linear retrieval complexity, it exhibits a high marginal benefit. In addition, replacing the semantic neighborhood with random neighbors causes a substantial decline in representation quality, highlighting the importance of context relevance for maintaining discriminative representations.

\subsection{Computational Efficiency and Running Time Analysis}\label{sec:efficiency}

To verify the efficiency advantage of the proposed framework in a real computational environment and empirically test the theoretical complexity analysis of Section~\ref{sec:complexity}, this section compares the running time required by different models and core modules to process all samples in the corresponding datasets. All time costs are measured on a single GPU (NVIDIA GeForce RTX 4060, 8GB memory). The experimental results are shown in Table~\ref{tab:runtime}.

\begin{table}[H]
\centering
\caption{Running time comparison of different models and core modules (unit: seconds).}
\label{tab:runtime}
\begin{tabular}{@{}lcc@{}}
\toprule
Method/Module & Cora & Citeseer\\
\midrule
Odin & 33.0321 & 32.6798\\
Patton & 41.4210 & 50.6013\\
CDE & 99.5567 & 110.0060\\
XC-R & 9.3370 & 9.8071\\
Semantic context encoding & 5.7588 & 7.1132\\
CLU-L & 22.7795 & 25.5776\\
CLU-H & 20.8303 & 22.3529\\
Exact Top-$m$ retrieval & 4.4808 & 4.7385\\
RAP-Top-$m$ retrieval & \textbf{1.0803} & \textbf{1.4665}\\
CAP-Top-$m$ retrieval (excluding clustering) & \underline{3.3340} & \underline{4.5534}\\
\bottomrule
\end{tabular}
\end{table}

Table~\ref{tab:runtime} reports the runtime of individual models or processing modules rather than the end-to-end runtime of XC, and the CAP-Top-$m$ entry excludes the upstream clustering step. In summary, the proposed framework achieves a favorable trade-off between representation quality and computational efficiency. The clustering operations (Leiden and HDBSCAN, about 20--25~s) take more time than the other steps proposed in this paper, but since each dataset only needs to be executed once during the preprocessing stage, their time share in the whole training--testing pipeline is not high. The running-time data provides clear empirical evidence for RQ3: owing to concept compression and the progressive-complexity mechanism design, our method can efficiently perform the coordinated expansion of global, local, and structural context under a tight computational budget (8GB consumer-grade GPU memory).

\section{Conclusion and Outlook}\label{sec:conclusion}

Synthesizing the above experiments, this paper analyzes the effectiveness and applicability conditions of concept-level cross-document context modeling from three aspects: multi-scale semantic interaction, relational enhancement, and computational efficiency.

First, regarding RQ1, the experiments verify the feasibility of constructing multi-scale semantic context within a compact concept space. Global semantic clusters provide an overall semantic reference through corpus-level prototypes, while Top-$m$ neighborhoods supplement local fine-grained information through similar documents. Both real cluster centroids and neighborhoods obtained by semantic retrieval are consistently better than random context, indicating that the representation gain mainly comes from the semantic relevance of the context rather than a simple expansion of the interaction range. Meanwhile, RAP-Top-$m$ and CAP-Top-$m$ reduce retrieval overhead through candidate-pool screening, providing a more scalable way of constructing local context while maintaining performance close to exact retrieval. The dual-layer adaptive gating DGF realizes the dynamic fusion of global and local information; the optimal context mechanism is not completely consistent across different tasks, indicating that global and local semantic information each have their own applicable conditions.

Second, regarding RQ2, observed relations can provide concept representations with association information that is difficult to capture through textual similarity alone. In the concept relevance prediction task, the XC-R relation-enhanced configuration is overall better than the corresponding XC-S configuration without explicit graph propagation, indicating that explicit graph-relation propagation can effectively supplement pure semantic information. This paper further uses the relation-enhanced document representations to reconstruct the global clusters and Top-$m$ neighborhoods, so that observed relations not only directly refine document concept representations but also guide the subsequent construction of semantic context. However, the existing experiments mainly verify the overall effect of this complete chain; the respective independent contributions of relation propagation and context reorganization still need to be distinguished by further ablation in future work.

Finally, regarding RQ3, the performance gains brought by various context mechanisms are strongly task-dependent. For relation-prediction tasks, explicit observed relations can yield substantial gains; while in fine-grained semantic matching tasks such as abstract retrieval and label retrieval, using semantic context without explicit graph propagation can achieve results comparable to, or even better than, relation-enhanced encoding, indicating that textual semantics and document observed relations are not always completely aligned. In addition, DGF dual-path fusion does not stably outperform a single path on all datasets, potentially reflecting information redundancy or overlap among contexts of different scales; and random semantic neighborhoods cause substantial performance degradation, further indicating that irrelevant context severely interferes with discriminative concept representations. Therefore, the core of cross-document context modeling is not the unrestricted introduction of more information sources, but the trade-off among context semantic quality, relation effectiveness, and computational overhead.

\textbf{Limitations.} Our study has several limitations. First, both clustering and Top-$m$ retrieval operate in a transductive manner over the representations of all documents, which may not transfer directly to fully inductive or streaming corpora; extending XC to the inductive setting is left for future work. Second, the empirical evaluation covers five text-attributed graph datasets on a single consumer-grade GPU, and larger or denser graphs are not examined. Third, the ablation and sensitivity analyses are mainly conducted on Cora, and a broader evaluation across datasets would further strengthen the conclusions. Fourth, all results are averaged over three runs, and formal hypothesis testing (e.g., confidence intervals or significance tests) is not performed, so small performance differences should be interpreted with caution. Finally, the pipeline relies on a frozen sentence encoder and, for abstract retrieval, on the quality of the generated summaries. A matched-compute comparison between token-level and concept-level context modeling remains to be conducted. Further controlled ablations are needed to isolate the effects of graph propagation and subsequent context reorganization.

Overall, the experimental results indicate that the value of concept compression lies not only in reducing the computational overhead of encoding a single document, but also in laying a viable representational foundation for corpus-level cross-document interaction. Global semantic prototypes, local semantic neighborhoods, and document observed relations can supplement document semantics from different dimensions, but the ultimate benefit depends heavily on the task type and the quality of the context itself. These findings provide empirical evidence for extending concept-level representation learning from isolated document encoding toward cross-document context-aware modeling.

\bibliographystyle{elsarticle-num}
\bibliography{refs}

\appendix

\section{Summary Generation Prompts}\label{app:A}

In the abstract retrieval experiments, this paper uses the following three prompts, corresponding to the three summary generation styles---normal (base), ultra-concise (short), and bullet-point (point)---all of which use Vicuna \cite{ref36} as the generation model. The \{text\} in the prompts is replaced by the body text of the document to be summarized.

\noindent\textbf{(1) Normal summary (base)}
\begin{quote}
USER: Summarize the following text concisely and accurately in English: \{text\}\\
ASSISTANT:
\end{quote}

\noindent\textbf{(2) Ultra-concise summary (short)}
\begin{quote}
USER: Write a super concise, fact-only English summary of the passage below. Limit the summary to at most two sentences, do not add extra opinions or details not mentioned in the text. \{text\}\\
ASSISTANT:
\end{quote}

\noindent\textbf{(3) Bullet-point summary (point)}
\begin{quote}
USER: Summarize the text in English with short bullet points. Each bullet records one core information, avoid redundant descriptions, strictly based on the original text. \{text\}\\
ASSISTANT:
\end{quote}

The outputs of the three prompts are uniformly used as the target summary of that document in the retrieval task: base retains relatively complete narrative information, short compresses the content into a factual statement of at most two sentences, and point presents the core information item by item in bullet form. During retrieval, Recall@1 is used to measure the degree of match between the document representation and the target summary, without additionally using edges or class labels.

\section{Category Mappings}\label{app:B}

Table~\ref{tab:B1} gives in detail the mapping between the arXiv CS subclasses and the aggregated field groups used in the experiments of this paper, merging similar fine-grained categories in the Arxiv2023 dataset to ensure the consistency of research-topic classification.

\setcounter{table}{0}
\renewcommand{\thetable}{B.\arabic{table}}
\renewcommand{\theHtable}{B.\arabic{table}}

{\footnotesize\setlength{\tabcolsep}{4pt}
\begin{longtable}{@{}p{0.33\textwidth}p{0.28\textwidth}p{0.30\textwidth}@{}}
\caption{arXiv CS field category mapping.}\label{tab:B1}\\
\toprule
Category group & Fine-grained category & Description\\
\midrule
\endfirsthead
\toprule
Category group & Fine-grained category & Description\\
\midrule
\endhead
\bottomrule
\endfoot
Artificial Intelligence \& Machine Learning & arxiv cs ai & Artificial Intelligence\\
 & arxiv cs lg & Machine Learning\\
 & arxiv cs ne & Neural Computing\\
Computer Vision \& Multimedia & arxiv cs cv & Computer Vision\\
 & arxiv cs mm & Multimedia\\
Natural Language Processing & arxiv cs cl & Computational Linguistics\\
 & arxiv cs ir & Information Retrieval\\
Systems \& Networks & arxiv cs os & Operating Systems\\
 & arxiv cs dc & Distributed Computing\\
 & arxiv cs ni & Networks\\
 & arxiv cs ar & Architecture\\
Data \& Databases & arxiv cs db & Databases\\
 & arxiv cs ds & Data Structures\\
 & arxiv cs si & Social Information Networks\\
Algorithms \& Theory & arxiv cs cc & Computational Complexity\\
 & arxiv cs dm & Discrete Mathematics\\
 & arxiv cs gt & Game Theory\\
 & arxiv cs ma & Mathematical Analysis\\
 & arxiv cs ms & Mathematical Software\\
Software Engineering \& Programming Languages & arxiv cs se & Software Engineering\\
 & arxiv cs pl & Programming Languages\\
 & arxiv cs fl & Formal Methods\\
 & arxiv cs cr & Cryptography \& Security\\
HCI \& Visualization & arxiv cs hc & Human-Computer Interaction\\
 & arxiv cs cg & Computer Graphics\\
 & arxiv cs gr & Graphics\\
Other & arxiv cs ce & Computational Engineering\\
 & arxiv cs cy & Computers \& Society\\
 & arxiv cs dl & Digital Libraries\\
 & arxiv cs gl & General Literature\\
 & arxiv cs it & Information Theory\\
 & arxiv cs lo & Logic\\
 & arxiv cs na & Numerical Analysis\\
 & arxiv cs oh & Other\\
 & arxiv cs pf & Performance Analysis\\
 & arxiv cs ro & Robotics\\
 & arxiv cs sc & Symbolic Computation\\
 & arxiv cs sd & Speech Recognition\\
 & arxiv cs st & Statistical Theory\\
 & arxiv cs sy & Systems Theory\\
 & arxiv cs et & Educational Technology\\
\end{longtable}
}

Table~\ref{tab:B2} gives the mapping between the fine-grained product categories and the aggregated field groups, used in the label retrieval and document classification experiments on the OGBN-Products subset.

{\footnotesize\setlength{\tabcolsep}{4pt}
\begin{longtable}{@{}p{0.33\textwidth}p{0.28\textwidth}p{0.30\textwidth}@{}}
\caption{Product category mapping.}\label{tab:B2}\\
\toprule
Category group & Fine-grained category & Description\\
\midrule
\endfirsthead
\toprule
Category group & Fine-grained category & Description\\
\midrule
\endhead
\bottomrule
\endfoot
Home and Living & Home and Kitchen & Home and Kitchen\\
 & Patio, Lawn and Garden & Patio, Lawn and Garden\\
 & Tools and Home Improvement & Tools and Home Improvement\\
 & Appliances & Appliances\\
 & Kitchen and Dining & Kitchen and Dining\\
 & Home Improvement & Home Improvement\\
 & Furniture and Décor & Furniture and Décor\\
 & Collectibles and Fine Art & Collectibles and Fine Art\\
Beauty and Personal Care & Beauty & Beauty\\
 & Luxury Beauty & Luxury Beauty\\
 & All Beauty & All Beauty\\
Cell Phones and Accessories & Cell Phones and Accessories & Cell Phones and Accessories\\
 & MP3 Players and Accessories & MP3 Players and Accessories\\
Health and Baby Care & Health and Personal Care & Health and Personal Care\\
 & Baby Products & Baby Products\\
 & Baby & Baby\\
Sports, Auto and Outdoors & Sports and Outdoors & Sports and Outdoors\\
 & Automotive & Automotive\\
 & GPS and Navigation & GPS and Navigation\\
 & Car Electronics & Car Electronics\\
Entertainment and Media & Books & Books\\
 & CDs and Vinyl & CDs and Vinyl\\
 & Movies and TV & Movies and TV\\
 & Software & Software\\
 & Video Games & Video Games\\
 & Digital Music & Digital Music\\
 & Kindle Store & Kindle Store\\
 & Buy a Kindle & Buy a Kindle\\
Toys, Fashion and Apparel & Toys and Games & Toys and Games\\
 & Clothing, Shoes and Jewelry & Clothing, Shoes and Jewelry\\
 & Amazon Fashion & Amazon Fashion\\
Electronics and Digital Gear & Electronics & Electronics\\
 & Computers & Computers\\
 & All Electronics & All Electronics\\
 & Camera and Photo & Camera and Photo\\
Grocery and Pet Supplies & Grocery and Gourmet Food & Grocery and Gourmet Food\\
 & Pet Supplies & Pet Supplies\\
Office and Industrial Goods & Office Products & Office Products\\
 & Industrial and Scientific & Industrial and Scientific\\
 & Office and School Supplies & Office and School Supplies\\
Hobbies, Gifts and Services & Arts, Crafts and Sewing & Arts, Crafts and Sewing\\
 & Musical Instruments & Musical Instruments\\
 & Magazine Subscriptions & Magazine Subscriptions\\
 & Purchase Circles & Purchase Circles\\
 & Gift Cards & Gift Cards\\
Unclassified Labels & (Empty Value) & Empty Value\\
 & \#508510 & \#508510\\
\end{longtable}
}

\end{document}